\pdfoutput=1

\documentclass[preprint,12pt, a4paper]{elsarticle}

\usepackage{amssymb}
\usepackage{hyperref}
\usepackage[utf8]{inputenc}
\usepackage{booktabs}
\usepackage{tabularx}
\usepackage{float}
\usepackage{makecell}
\hypersetup{hidelinks}
\usepackage{xurl}
\usepackage{anyfontsize}
\usepackage{graphicx}
\usepackage{pdfpages}
\graphicspath{{figures/}}

\journal{SoftwareX}

\begin{document}

\begin{frontmatter}

\title{Syxplain: A language-model agent system for interpretable equation discovery with symbolic regression}

\author[dsaim,bai]{Patrik P. S\"{u}li\corref{cor1}}
\ead{suli.patrik@uni-obuda.hu}
\author[hunrenai]{Gerg\H{o} Szab\'{o}}
\ead{szabo.gergo@hun-ren.hu}
\author[dsaim,bai,pcrc]{Gy\"{o}rgy Eigner}
\ead{eigner.gyorgy@uni-obuda.hu}
\author[car]{N\'andor Fodor}
\ead{fodor.nandor@atk.hu}
\author[hunrenai,car]{Roland Holl\'{o}s\corref{cor1}}
\ead{hollos.roland@atk.hu}

\cortext[cor1]{Corresponding author.}

\affiliation[dsaim]{organization={Doctoral School of Applied Informatics and Applied Mathematics, Obuda University},
            addressline={B\'{e}csi \'{u}t 96/B},
            city={Budapest},
            postcode={1034},
            country={Hungary}}
\affiliation[bai]{organization={Biomatics and Applied Artificial Intelligence Institute, John von Neumann Faculty of Informatics, Obuda University},
            addressline={B\'{e}csi \'{u}t 96/B},
            city={Budapest},
            postcode={1034},
            country={Hungary}}
\affiliation[hunrenai]{organization={HUN-REN AI Service Center},
            addressline={Alkotm\'{a}ny u.~29},
            city={Budapest},
            postcode={1054},
            country={Hungary}}
\affiliation[pcrc]{organization={Physiological Controls Research Center, Obuda University},
            addressline={B\'{e}csi \'{u}t 96/B},
            city={Budapest},
            postcode={1034},
            country={Hungary}}
\affiliation[car]{organization={HUN-REN Centre for Agricultural Research},
            addressline={Brunszvik u.~2},
            city={Martonv\'{a}s\'{a}r},
            postcode={2462},
            country={Hungary}}

\begin{abstract}
Usually, finding a numerical relationship in tabular data means discovering the structure
and the parameters of an equation at the same time, while minimising the misfit between the
model and the data. Symbolic regression performs this search, but it needs expert
configuration, a low error alone can favour an equation that fits for the wrong reason, and a formula is not interpretable on its own. Syxplain is an open-source web application that finds candidate equations and selects among them using the
scientific context. A large language model (LLM) agent configures and steers PySR and sparse
identification of nonlinear dynamics (SINDy) searches without access to known equations, and
these searches only propose candidates. Numerical code fits each candidate, excludes those
that conflict with the context or with the literature (retrieved by an LLM web search or supplied by the user), and ranks the rest by cross-validated error. The recommended equation
is scored on a holdout, checked against a noise ceiling and known equations, and explained by an
LLM with reference to the literature. The searches run locally or as jobs on a Slurm
high-performance computing cluster, and users work through a web interface or a REST API.
Through the Model Context Protocol (MCP) endpoint, any MCP-capable assistant or agent system
can call Syxplain as a tool. Three use cases, started through this endpoint, on synthetic
coating-line data, soil chemistry data and a river-temperature time series, show the
Syxplain workflow.
\end{abstract}


\end{frontmatter}

\section*{Required Metadata}
\label{sec:metadata}

\section*{Current code version}
\label{sec:codeversion}

\begin{table}[H]
\begin{tabularx}{\linewidth}{|l|>{\raggedright\arraybackslash}X|>{\raggedright\arraybackslash}X|}
\hline
\textbf{Nr.} & \textbf{Code metadata description} & \textbf{Value} \\
\hline
C1 & Current code version & v1.0.0 \\
\hline
C2 & Permanent GitHub link to code/repository used for this code version & \url{https://github.com/HUN-REN-AI1Science/syxplain/tree/v1.0.0} \\
\hline
C3 & Legal Code License & MIT License \\
\hline
C4 & Code versioning system used & git \\
\hline
C5 & Software code languages, tools, and services used & Python 3.10, TypeScript (React), FastAPI, DSPy, PySR (Julia), PySINDy, pmdarima, SHAP, PostgreSQL, Keycloak, Docker, Slurm (slurmrestd) \\
\hline
C6 & Compilation requirements, operating environments \& dependencies & Docker with Compose v2; an LLM provider API key; optional Slurm cluster with slurmrestd for remote searches \\
\hline
C7 & If available Link to developer documentation/manual & \url{https://github.com/HUN-REN-AI1Science/syxplain/tree/v1.0.0/docs} \\
\hline
C8 & Support email for questions & suli.patrik@uni-obuda.hu \\
\hline
\end{tabularx}
\caption{Code metadata}
\label{tab:codemetadata}
\end{table}

\section{Motivation and significance}
\label{sec:motivation}

\subsection{Scientific problem}
\label{sec:problem}

Many research questions ask for a formula rather than a prediction, for example how plant-available
phosphorus depends on soil chemistry or how the temperature of a river responds to the air
temperature. A closed-form equation can be checked against theory and transferred to new
conditions, which a black-box model cannot \cite{rudin2019stop}. Symbolic regression (SR)
searches the space of mathematical expressions for such equations
\cite{koza1992genetic,schmidt2009distilling}, and open-source engines are
available, among them PySR \cite{cranmer2023interpretable,pysr_software}, AI Feynman
\cite{udrescu2020ai} and the sparse identification of nonlinear dynamics (SINDy)
\cite{brunton2016discovering,desilva2020pysindy,pysindy_software}.

A symbolic search finds the structure and the parameters of an equation at the same time,
guided by the misfit between the equation and the data. Applying it to measured data still
leaves three tasks to an expert. First, the search must be configured: the operators,
features and target transform decide which equations can be found; a broad choice makes
the search space intractable, and a narrow one can exclude the true form. Second, even
when the structure is known, as in a differential-equation model, estimating the parameters
and checking that the data determine them requires dedicated methods
\cite{kisbenedek2025tumor,domeny2025mcmc}. When it is not, the
engine returns a Pareto front of equations that trade accuracy against complexity
\cite{cranmer2023interpretable,soule1998parsimony}, and a low error does not show that an
equation describes the relationship that produced the data. An equation can fit well for the wrong reason, for example through a
variable that varies together with the cause without acting on the target, and it can
return impossible values between the measured points. Third, an equation has to be related to existing knowledge before it can be interpreted: it
may rediscover a textbook law, extend one, or reveal a relationship not reported before. This
requires a literature search and refitting of the known formulas on the same data, which the engines do not provide.

Tasks two and three concern what an equation states about the data, which can be made
precise with three spaces. The symbol space holds the variables of the
data, the features and the target, each with its meaning and unit as the user describes
it. The operator space holds the operators and the simple functional blocks from which
expressions are built, for example $+$, $\times$, $/$, $\log$, $\exp$ and a saturation
block $x/(K+x)$. The formula space is the complete set of relationships among subsets of
the symbols: for acceleration $a$, velocity $v$, distance $s$ and time $t$, the relationships $v = a\,t$ and
$v = s/t$ each connect a subset of them, and the equation for the target is one
relationship among several.

A symbolic search moves in the operator space over the symbol space and is judged by the
misfit alone. The software described here adds a judgement in the formula space, called coherence. The
literature states relationships among the symbols, for the target and among the other
variables. The context gives each symbol a physical meaning; from the meaning
and unit of the target, the software derives a plausible range for the values of the equation. An equation is kept only if it conflicts
with neither. This follows Quine's holism, in which a statement
is tested together with the rest of accepted knowledge \cite{quine1951two}.
Configuring the search means choosing the symbols and the operator space; coherence
addresses the second and third tasks.

\subsection{Related software and contribution}
\label{sec:related}

Large language models (LLMs) have recently been combined with equation discovery. In
LLM-SR \cite{shojaee2025llmsr}, in-context symbolic regression \cite{merler2024context} and
FunSearch \cite{romera2024mathematical}, the LLM proposes candidate expressions or programs
that are then fitted and scored. In this design the knowledge stored in the LLM enters the
search directly, so a well-known law may be reproduced from the LLM's training data even
when the data do not support it \cite{shojaee2025llmsrbench}.

In recent SoftwareX tools from other fields, the LLM agent instead operates numerical
engines that do the computation.
SmartControl translates design requirements into numerical targets for controller
optimisation \cite{tohma2025smartcontrol}, the MRAC-LLM Toolbox keeps the LLM in an advisory role over adaptive control laws \cite{aydin2026mracllm}, GMFAgent selects and
weights ground-motion prediction models \cite{zhao2026gmfagent}, and EnergyPlus-MCP and
OpenStudio-MCP expose building-energy simulators to LLM agents as tools through the Model
Context Protocol (MCP) \cite{li2025energyplusmcp,ball2026openstudiomcp}. Other tools pair machine-learning
models with SHapley Additive exPlanations (SHAP) \cite{veradelagarza2026autoaimstudio,abbas2026concreteml}, or
derive model structure from data through dimensional analysis \cite{williams2025labda} and
term selection \cite{wang2026fastcan}. Table~\ref{tab:comparison} compares six of these tools with Syxplain. To our knowledge, none of them returns closed-form equations from an
agent-steered symbolic search, checks them for coherence with the scientific context and
the literature, and explains them.

\begin{table}[!ht]
\centering
\caption{Capabilities of Syxplain and related software, as described in the cited
publications. \checkmark: provided; --: not provided.}
\label{tab:comparison}
\vspace{4pt}
\footnotesize\setlength{\tabcolsep}{3pt}
\begin{tabular*}{\linewidth}{@{}l@{\extracolsep{\fill}}cccccc@{}}
\toprule
Software & \makecell{Closed-form\\equations} & \makecell{LLM-\\steered} & \makecell{Known\\equations} & \makecell{Equation\\interpretation} & \makecell{Coherence\\check} & \makecell{No-code\\interface} \\
\midrule
PySR \cite{cranmer2023interpretable}                   & \checkmark & --         & --         & --         & --         & --         \\
SINDy \cite{brunton2016discovering}                    & \checkmark & --         & --         & --         & --         & --         \\
LLM-SR \cite{shojaee2025llmsr}                         & \checkmark & \checkmark & --         & --         & --         & --         \\
LabDA \cite{williams2025labda}                         & \checkmark\textsuperscript{a} & -- & -- & --  & --         & \checkmark \\
SmartControl \cite{tohma2025smartcontrol}              & --         & \checkmark & --         & --         & --         & \checkmark \\
AutoAIM Studio \cite{veradelagarza2026autoaimstudio}   & --         & --         & --         & --         & --         & \checkmark \\
\textbf{Syxplain}                                      & \checkmark & \checkmark & \checkmark & \checkmark & \checkmark & \checkmark \\
\bottomrule
\end{tabular*}

\smallskip
\raggedright\footnotesize Equation interpretation: explained in plain
language with reference to the literature. Coherence check: tested against the scientific context
and the literature. \textsuperscript{a}\,Scaling laws between dimensionless groups, from dimensional
analysis.
\end{table}

In Syxplain, an LLM agent designs candidate formulas and launches targeted PySR and SINDy
searches without access to known equations, and numerical code fits every candidate. After the exploration, the discoveries are compared with named laws and with the literature;
the recommended equation is chosen coherence first and metric second
(Section~\ref{sec:functionalities}), and an LLM explains it.

Users reach Syxplain through a web application, in which they upload a table and describe
the problem (Section~\ref{sec:workflow}), through a REST API for scripts, or through an MCP
endpoint. The endpoint exposes the analysis as tools, like the simulators above, so a chat
assistant or another agent system can run an analysis as one step of its own work.

\section{Software description}
\label{sec:description}

\subsection{Software architecture}
\label{sec:architecture}

\begin{figure}[!ht]
  \centering
  \includegraphics[width=\linewidth]{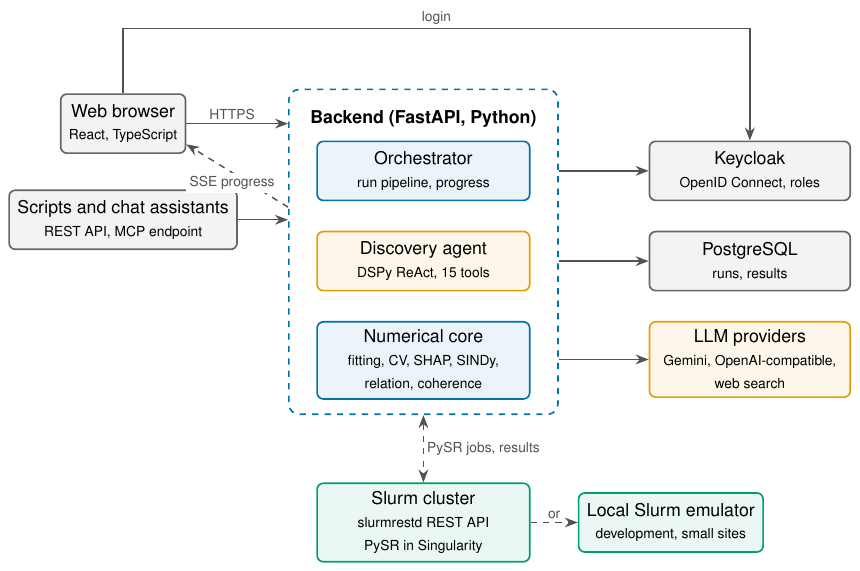}
  \caption{Architecture of Syxplain. Solid arrows: requests; dashed arrows: asynchronous
  jobs and progress events.}
  \label{fig:architecture}
\end{figure}

Syxplain is a web application built from containerised services (Fig.~\ref{fig:architecture}).
A React and TypeScript frontend guides the user through upload, problem definition and
results, with live progress. A FastAPI backend
in Python contains the orchestrator, which runs the analysis pipeline; the discovery
agent; and the numerical core, which performs fitting, cross-validation, SHAP, SINDy, the
relation to known equations and the coherence checks. Runs and results are stored in
PostgreSQL. Keycloak provides authentication through OpenID Connect and the user roles.

PySR searches are the only compute-intensive step, so each runs as one job on a Slurm
cluster, and the web server coordinates the jobs.
The backend submits the job through the slurmrestd REST API, so neither an SSH connection
nor a shared file system is needed, and a worker on the compute node fetches its input
once and posts progress and the resulting Pareto front back. The jobs make no LLM calls,
so no LLM key or user credential reaches the cluster. A local Slurm emulator provides the same REST interface. LLM calls are made through DSPy
\cite{khattab2024dspy,dspy_software}; Gemini LLMs and any OpenAI-compatible endpoint are
supported, with server-side keys or the user's own key.

\subsection{Software functionalities}
\label{sec:functionalities}

\begin{figure}[!ht]
  \centering
  \includegraphics[width=\linewidth]{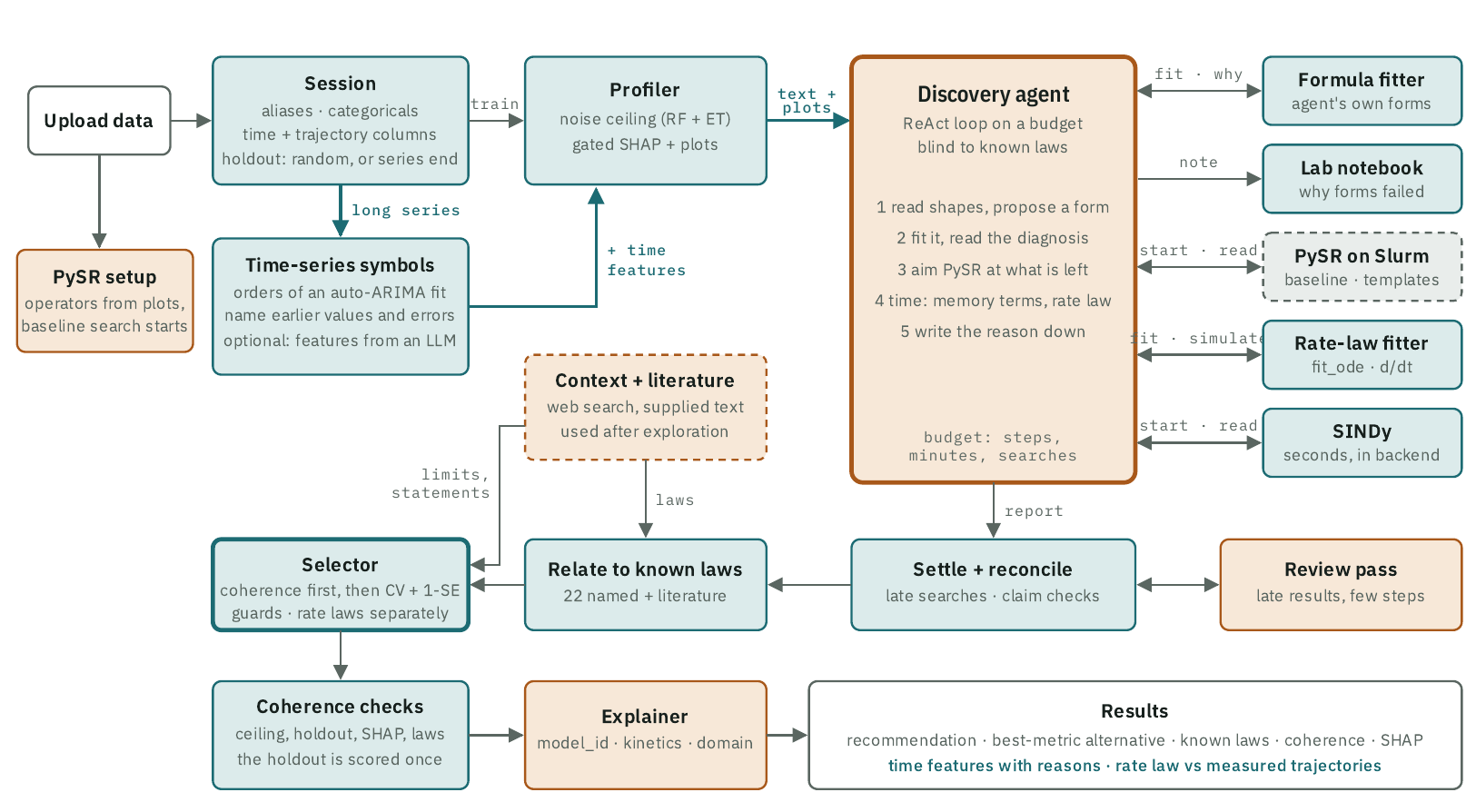}
  \caption{Analysis pipeline. Orange: LLM steps; teal: deterministic code; grey dashed:
  jobs on the Slurm cluster; orange dashed: LLM steps in the background, whose results
  are used only after exploration.}
  \label{fig:pipeline}
\end{figure}

An analysis runs through the pipeline in Fig.~\ref{fig:pipeline}. In what follows, a model
is a fitted equation; a formula is one written by the agent, and a discovery is one that the
agent or a search produced.

\begin{table}[!ht]
\centering
\caption{LLM steps of Syxplain, in the order in which they run. All run in the backend; none
runs on the cluster.}
\label{tab:llmsteps}
\vspace{4pt}
\footnotesize\renewcommand{\arraystretch}{1.12}
\begin{tabularx}{\linewidth}{@{}>{\raggedright\arraybackslash\leftskip=0.9em}p{0.27\linewidth}>{\raggedright\arraybackslash}X>{\raggedright\arraybackslash}X@{}}
\toprule
\multicolumn{1}{@{}l}{Step} & Input & Output \\
\midrule
\multicolumn{3}{@{}l}{\emph{Before a run}} \\
Column descriptions\textsuperscript{a} (on request) & project description, column names & suggested variable descriptions \\
\addlinespace[5pt]
\multicolumn{3}{@{}l}{\emph{At the start of the run}} \\
PySR configuration & data statistics, problem description, one scatter plot per feature & operators, iterations, maximum expression size \\ \addlinespace[2pt]
Feature proposal and selection (optional, long time series) & description of the series; measured gain of each candidate feature & lag and period features (up to 40 proposed, up to 8 selected) \\
\addlinespace[5pt]
\multicolumn{3}{@{}l}{\emph{In the background, during exploration}} \\
Context reading & project description, meaning and unit of the target & realistic limits of the target, with the reason \\ \addlinespace[2pt]
Literature research, web\textsuperscript{b} (default) & variable descriptions & published equations with citations (at most 12 per run); statements with their validity; relationships \\ \addlinespace[2pt]
Literature research, supplied (if text is supplied) & the text (up to 60\,000 characters), variable descriptions & equations, statements and relationships stated in the text \\
\addlinespace[5pt]
\multicolumn{3}{@{}l}{\emph{Exploration, after profiling}} \\
Discovery agent & problem description, data overview with SHAP text, SHAP plots, budget; 15 tools & report with the agent's preferred models, rejected forms and open questions \\ \addlinespace[2pt]
Review pass (if search results are unread) & previous report, late search results & updated report \\
\addlinespace[5pt]
\multicolumn{3}{@{}l}{\emph{After model selection}} \\
Explanation & structured run summary, SHAP plots & findings, per-equation explanations, domain-plausibility checks \\
\bottomrule
\end{tabularx}

\smallskip
\raggedright\footnotesize All steps use the configured main LLM (\texttt{gpt-6.1-sol} in the runs of
Section~\ref{sec:examples}). \textsuperscript{a}\,A smaller LLM for short tasks
(\texttt{gpt-5-mini} on the hosted instance). \textsuperscript{b}\,With the web-search
tool.
\end{table}

Table~\ref{tab:llmsteps} lists the LLM steps. They do not exchange messages: the
orchestrator runs them in a fixed order and passes data through a discovery session, which
holds every fitted model, the searches and the agent's notes (the lab notebook). The agent changes this state
only through its tools, and the results of the context reading and the literature research
are kept outside them, so only computed values pass from one step to the next.

Before the agent starts, the run submits a baseline PySR search and profiles the data. The
profile includes a noise ceiling, an estimate from tree ensembles of the best accuracy any
model can reach on the data, and SHAP values
\cite{lundberg2017unified,shap_software} of a random forest, which the agent receives as
text and as plots (details in Supplementary Section~S8).

During exploration, the agent writes its own candidate formulas. Each is fitted by
nonlinear least squares and returned with diagnosed shortcomings, such as a wrong curve shape and
where it occurs, a missing variable, parameters that the data do not determine, or a fit
already at the noise ceiling. Guided
by these diagnoses, the agent launches targeted PySR searches, for which it chooses the
features, operators and target transform and supplies its best formulas as warm starts.
It records rejected forms and their reasons in a lab notebook that the explanation step
later reads.

For a time series of at least 20 points, evenly spaced or not, an automatic seasonal
autoregressive integrated moving average (ARIMA) search
\cite{hyndman2008automatic,pmdarima_software} with the current features as regressors
runs on the training rows before the first search. Its orders determine which earlier
values of the target, and which earlier one-step-ahead errors of that fit, are added as
features (Supplementary Section~S5.1); the ARIMA model itself is never a candidate. Optionally, an LLM proposes lagged
and period-aggregate features. The holdout then becomes chronological, and the agent can
search rate equations $\mathrm{d}y/\mathrm{d}t = f(\cdot)$ with SINDy; a rate equation whose simulation
diverges cannot be recommended.

After exploration, the discoveries are compared with two
sets of references: a catalogue of 22 classic functional forms and named laws (for example
Mitscherlich, Michaelis--Menten and Freundlich), fitted using the same variables as
the discoveries, and equations of the literature, fitted with the published constants as
starting values. Code compares the
predictions of each pair and classifies the relation as \emph{equivalent} (a rediscovery),
\emph{similar}, \emph{partial} or \emph{different}.

Both kinds of literature research, the web search (the default) and the reading of
supplied text, return equations for the target and
four kinds of statement about it: that a variable is not a cause, that the target rises or
falls with a variable, a limiting value, and an operating range. They also return
relationships among the other variables, which are measured on the held-out rows to show
whether the literature describes the data.

Model selection is coherence first and metric second. A model is coherent when it
conflicts with no statement of the context and no valid statement of the literature. Code
excludes models with a non-positive cross-validated (CV) $R^2$, a fit rated poor or
ill-conditioned parameters, uses named and
literature equations only as references, and then excludes every model that is not coherent. For
the context, an LLM step derives the realistic limits of the target from its meaning and
unit (a concentration cannot be negative); a model conflicts when it returns values outside
these limits for feature values inside the range of the data. Supplied literature counts as
valid, and the LLM labels each web statement as valid, of unknown validity or not valid for
the data. The remaining models are ranked by 5-fold cross-validated error on the training
rows, and every model within one standard error of the lowest error counts as equally good.
Statements of unknown validity are applied only among these models; then the agent's
highest-ranked choice among them is taken, and otherwise the simplest.
If no discovered model is coherent, a coherent equation of the literature is recommended. A 20\%
holdout is scored once; datasets with fewer than 40 rows use cross-validation only.

When the model with the best metric was excluded, it is shown beside the
recommendation with their distance in standard errors. If it uses a variable that the
literature states is not a cause, code measures how much of the recommendation's unexplained
variance this variable explains: at least half indicates that the data contradict the
literature statement, and less than half indicates a \emph{wrong relationship}.

The coherence checks are a separate, wider set of tests of the recommended equation:
against the noise ceiling, the holdout, the SHAP effects, the named laws and the literature equations,
the statements of the context and the literature, the identifiability of its parameters
and the agent's final report. Each check returns \emph{agrees}, \emph{caution} or
\emph{conflict}, and the worst is the overall verdict; Supplementary
Section~S2 gives the rules and their thresholds.

Finally, an LLM writes the report, which states what the equation says, how it relates to
known equations and where it fits poorly. It adds what code cannot assess,
such as whether effect directions and limiting behaviour are plausible in the domain, but
it cannot change the computed checks.

\subsection{User workflow and interface}
\label{sec:workflow}

After a CSV or Excel file of up to
50\,MB has been uploaded and checked, the user writes the project description, chooses the
target and describes each feature; an LLM can suggest missing descriptions from the
column names. An optional field takes the user's own literature as text, and the web
literature research can then be switched off. Users without access to the server's LLM
keys enter their own key, which is used only for that run and is not stored. While the
analysis runs, a live view shows the current phase, the agent's latest reasoning, the best
equation so far and the searches on the cluster.

\begin{figure}[!ht]
  \centering
  \includegraphics[width=0.9\linewidth]{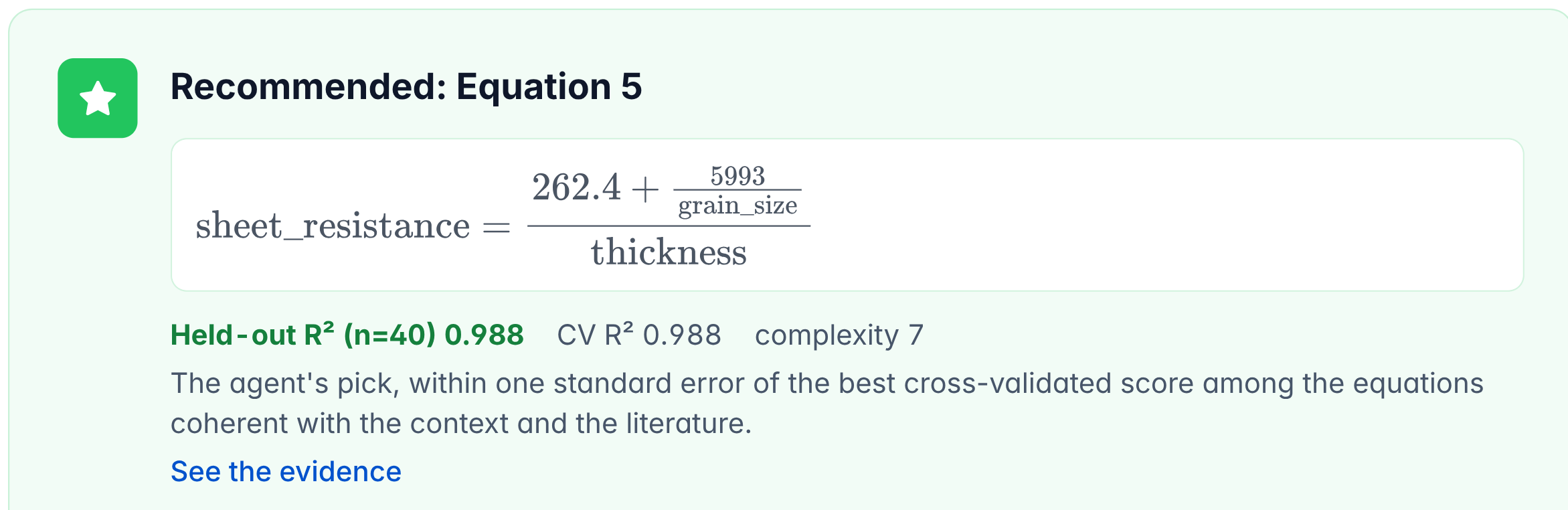}\\[2pt]
  {\footnotesize (a)}\\[6pt]
  \includegraphics[width=0.9\linewidth]{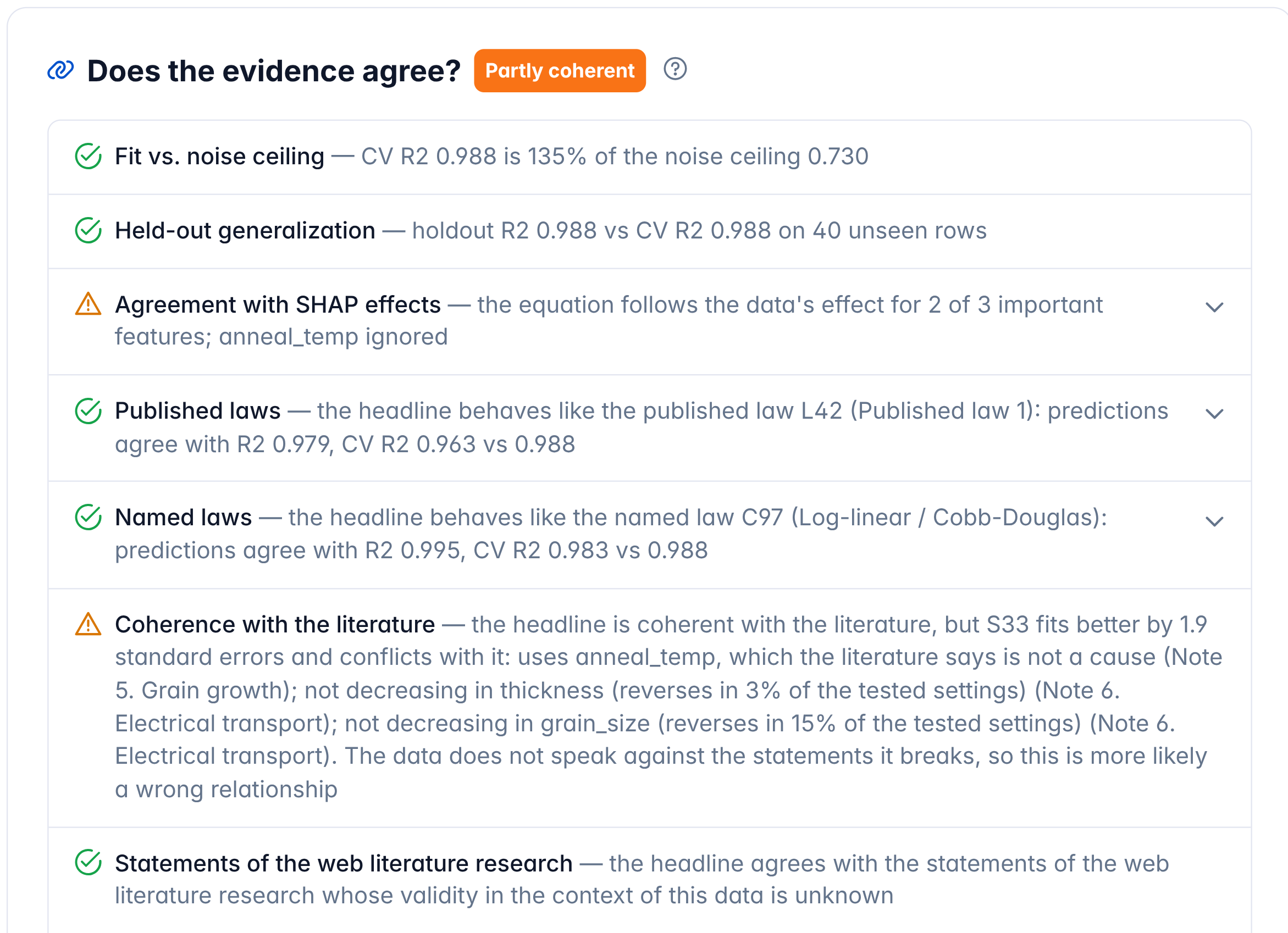}\\[2pt]
  {\footnotesize (b)}
  \caption{Results page for the sheet-resistance run: (a) the recommended equation
  with its scores; (b) the first seven of the ten coherence checks, which report a
  better-fitting model (S33) and its conflicts with the supplied literature. The badge
  ``Partly coherent'' is the overall verdict caution, and ``headline'' is the
  recommended equation.}
  \label{fig:results}
\end{figure}

The results page (Fig.~\ref{fig:results}) opens with a summary of the main features,
followed by the recommended equation with its holdout and cross-validated accuracy. Each alternative equation can be opened to show a term-by-term explanation and
a measured-versus-predicted plot. The evidence section lists the coherence checks and
expands into the SHAP analysis, the relations to known equations and the equations and statements
of the literature. 

\subsection{Agent loop and programmatic interfaces}
\label{sec:implementation}

The discovery agent is a DSPy ReAct loop \cite{yao2023react} with 15 tools for describing the data, fitting and
inspecting formulas and rate equations, running PySR and SINDy searches, and writing to the
notebook. No tool gives access to the law catalogue or the literature, so the tool set itself keeps known equations out of the exploration. The agent works within configurable
budgets (by default 40 reasoning steps, six PySR searches, six SINDy searches and 150
minutes), and a reconciler checks every model identifier and $R^2$ value cited in its
report against the stored models (see Supplementary Section~S8).

The backend serves the web interface, which accepts only Keycloak tokens, and two
programmatic interfaces, which accept a personal API key or a Keycloak token and are
rate-limited per credential. The REST API under \texttt{/api/v1} starts analyses, lists
and polls runs, downloads plots and cancels runs.

The MCP endpoint at \texttt{/mcp} has five tools. They start an analysis from CSV text with the problem description and optional
literature, report its status, return a compact result (the recommended equation and the
shortlist with their scores, the comparison with known equations and the explanation), list the
runs and cancel a run. A run takes minutes, so the calling agent starts it and polls its status. Any MCP client can connect, and a chat platform connects as one
technical account, so its users need no Syxplain account. Such runs use the server's LLM
keys and appear in the web interface like any other run.

The token use and cost of each analysis
are stored with its result. The repository contains a test suite of 246 test functions
that runs without a database, cluster or LLM key and is run by continuous integration.

\subsection{Sample code snippets analysis}
\label{sec:snippets}

One request to the REST API uploads the data with the problem description; the run is then
polled for its results:

\begin{verbatim}
curl -X POST https://<host>/api/v1/analyze \
  -H "X-API-Key: $SYXPLAIN_API_KEY" \
  -F "file=@data/example_1/sample_data.csv" \
  -F "params=$(cat data/example_1/problem_description.json)"
# -> {"run_id": "...", "status_url": "/api/v1/runs/..."}
\end{verbatim}

\section{Illustrative examples}
\label{sec:examples}

Three use cases show how the recommendation is chosen: a synthetic system whose generating equations are
known, measured soil data, and an observed time series
(Table~\ref{tab:usecases}). Each is a single run on the hosted instance with the Slurm
backend, started through the MCP endpoint in November 2026. The runs demonstrate the behaviour of the software and are not
a benchmark. Supplementary Sections~S3 to~S5 describe each use case in full, and
Section~S9 lists the data and the result records.

\begin{table}[!ht]
\centering
\caption{The three use cases. Eligible models passed the exclusion criteria of the
selection (Section~\ref{sec:functionalities}).
Holdout $R^2$ is measured once on rows not used to fit or select any model; the river series is
scored one step ahead. ``Best metric better by'': distance in standard errors (SE)
between the recommendation and the discovered model with the lowest cross-validated error
(growth rate: the agent's choice, within one SE of it).}
\label{tab:usecases}
\vspace{4pt}
\footnotesize\setlength{\tabcolsep}{3pt}\renewcommand{\arraystretch}{1.1}
\begin{tabularx}{\linewidth}{@{}>{\raggedright\arraybackslash}p{0.25\linewidth}*{4}{>{\centering\arraybackslash}X}@{}}
\toprule
 & \multicolumn{2}{c}{Coating line} & Soil & River water \\
\cmidrule(lr){2-3}\cmidrule(lr){4-4}\cmidrule(lr){5-5}
Target & growth rate & sheet resistance & phosphorus & temperature \\
\midrule
Data & synthetic & synthetic & measured & observed series \\
Rows & 200 & 200 & 119 & 606 days \\
Literature research & supplied with a false sentence, web & supplied, web & web & web \\
\addlinespace
Coherent, of the eligible models & 2 of 39 & 10 of 36 & 5 of 7 & 45 of 45 \\
Recommendation & equation of the literature & agent formula & discovered equation & discovered equation \\
Best metric better by & 38.1 SE & 1.9 SE & 0.4 SE & 0.3 SE \\
\addlinespace
Holdout $R^2$ & 0.467 & 0.988 & 0.525 & 0.986 \\
Overall verdict & conflict & caution & caution & caution \\
\addlinespace
Run time & 28.3 min & 21.0 min & 11.6 min & 12.6 min \\
LLM cost & USD 1.14 & USD 1.41 & USD 1.65 & USD 1.32 \\
\bottomrule
\end{tabularx}
\end{table}

The synthetic use case is a fictitious coating line whose data were generated from six
known equations, with seven invented literature notes (pseudopapers) supplied as text. For the growth rate, one false sentence was added to the notes, and only
equations of the literature remained coherent. The recommended equation reached a holdout $R^2$ of
0.47, against 0.90 for the agent's discovered choice on the same 40 rows, and one coherence
check reported that the data contradict the false statement; the overall verdict was
conflict, because it reaches only 61\% of the noise ceiling. For the sheet resistance, with
notes that agree with the generating equations, the recommendation had the form of the
generating equation; the model with the best metric used a variable that acts only through
another one, and the check classified it as more likely a wrong relationship
(Fig.~\ref{fig:results}).

In the soil use case, ammonium-lactate-soluble phosphorus (AL-P$_2$O$_5$) is predicted
from Mehlich-3 phosphorus \cite{mehlich1984} ($P_{\mathrm{M3}}$), pH (KCl), organic matter, lime content and
soil type of 119 samples.
The context reading returned a lower limit of zero for the target. Two of the seven
eligible models were excluded because, for feature values inside the range of the data, they
return values near $-15\,800$, while the measured values lie between 15 and 1800. The
recommended equation is
\begin{equation}
\mathrm{AL}\mbox{-}\mathrm{P_2O_5} = \exp\!\left(-0.01687P_{\mathrm{M3}}
  + \left[0.7701\ln(0.1032P_{\mathrm{M3}})\right]^2 + \sqrt{\mathrm{pH}} + 1.899\right),
\label{eq:recommended}
\end{equation}
whose CV $R^2$ of 0.50 on the 95 training samples is at the noise ceiling of 0.49, and
whose holdout $R^2$ on the 24 held-out samples is 0.53; the best equation of the web
literature reached 0.10 and 0.43. The overall verdict was
caution, because the equation omits lime content and organic matter, which account
for 27\% of the SHAP attribution of the random forest.

In the time-series use case, 606 daily water temperatures of a river, the ARIMA orders
$(1,1,2)$ added the water temperature and the fit error of the two previous days as
features, and the recommended equation uses both kinds. No statement excluded a model,
because the description of the target named no unit and the statements of the web
literature research were of unknown validity.

\section{Impact}
\label{sec:impact}

Without such a tool, a domain scientist who asks whether a dataset follows a closed-form
relationship has to configure an SR engine, choose an equation from its Pareto front and
search the literature for comparable equations. Syxplain performs these steps in one run
(12 to 28 minutes in the use cases), records why each rejected form failed, and reports the result with
evidence for and against it. The following questions can therefore be asked of each new
dataset: whether an empirical calibration used
in practice, such as a conversion between soil tests or a pedotransfer function, holds on
new data; whether a textbook law is rediscovered when the search has no access to it; and
whether a better-fitting equation that contradicts the literature indicates an error in
the equation or in the literature (Section~\ref{sec:examples}).

The lab notebook and the stored run records allow each analysis to be audited
afterwards.

No step of the pipeline is specific to one domain, and the time-series mode also handles unevenly sampled
series.
On the hosted instance at \url{https://syxplain.ai1science.net}, 56 accounts were
registered between February and October 2026. Outside the author group, 12 researchers
from nine institutions, seven of them HUN-REN research centres, ran 71 analyses, of which 50 completed, on 36 datasets.
Because the source code is released under the MIT licence, other groups can run their own
instance on a laptop or a server, with or without a Slurm cluster. The server can use any OpenAI-compatible
endpoint, so an institution can run an LLM it hosts itself and keep its data on its own infrastructure;
only the web literature research requires the OpenAI web-search interface, and supplied
literature can replace it. Through the REST API,
the same problem description can be run on many datasets, for example to test whether one
calibration holds across sites, years or laboratories, and the result record of
each run can be retrieved as JSON. Through the MCP endpoint, an assistant that analyses data for a user can
pass a table to Syxplain and use the returned equation with its checks. The catalogue of
named laws is defined in one module and can be extended with laws from other fields. There
is currently no commercial use.

\subsection{Limitations}
\label{sec:limitations}

The results depend on the LLM: different LLMs, and repeated runs of one, can explore
different formulas, so an equation should be confirmed by repeated runs or on
independent data before it is interpreted. The web literature research is limited by the coverage of the web search; in the runs so far it marked all its
statements as of unknown validity, so none has yet excluded an equation. The context gives
limits only when the meaning and unit of the target are stated, and its statements and
those of the literature are tested on ordinary equations, not yet on rate equations. The noise ceiling is estimated
with tree ensembles and can be too low; in the sheet-resistance run it was 0.73, while
the recommendation reached a CV $R^2$ of 0.99. Physical units are not yet used to constrain the
search (see also
Supplementary Section~S7).

\section{Conclusions}
\label{sec:conclusions}

Syxplain is an open-source web system that finds closed-form equations in tabular and
time-series data. An LLM agent plans the search and steers PySR and SINDy, while numerical
code fits the candidates, excludes those that conflict with the scientific context or
the literature, selects the recommended equation among the rest by cross-validation,
scores it on a holdout, and checks it against the noise ceiling, the SHAP effects and
known equations.
Syxplain is available as source code with Docker Compose files and as a hosted service,
and is used through its web interface or its REST API; through its MCP endpoint, other
agent systems can use it as a tool.

\section*{CRediT authorship contribution statement}
\textbf{Patrik P. S\"{u}li:} Conceptualization, Methodology, Software, Investigation,
Validation, Visualization, Writing -- original draft, Writing -- review \& editing.
\textbf{Gerg\H{o} Szab\'{o}:} Methodology, Software, Data curation, Writing -- review \&
editing.
\textbf{Gy\"{o}rgy Eigner:} Supervision, Funding acquisition, Writing -- review \& editing.
\textbf{N\'{a}ndor Fodor:} Resources, Data curation, Funding acquisition, Writing -- review \&
editing.
\textbf{Roland Holl\'{o}s:} Conceptualization, Methodology, Software, Supervision, Project
administration, Writing -- review \& editing.

\section*{Declaration of competing interest}
The authors declare that they have no known competing financial interests or personal
relationships that could have appeared to influence the work reported in this paper.

\section*{Funding}
This work was supported by the Distinguished Program of Obuda University (Gy\"{o}rgy
Eigner) and by the National Research, Development and Innovation Office [grant number
ADVANCED 150795] (N\'{a}ndor Fodor). The funding sources had no involvement in the design
of the software, in the collection, analysis and interpretation of data, in the writing
of the article or in the decision to submit it for publication.

\section*{Data availability}
The datasets of Section~\ref{sec:examples}, with their problem descriptions, the
supplied literature and the generator of the synthetic data, are in the \texttt{data/}
directory of the GitHub repository and are archived with release v1.0.0 of the source
code on Zenodo \cite{syxplain_zenodo}; the river series is from the US Geological Survey
\cite{usgs_nwis} (public domain). The same files and the result records of the runs, as
returned by the REST API, are archived as a dataset on Zenodo \cite{syxplain_data_zenodo}.

\section*{Declaration of generative AI and AI-assisted technologies in the manuscript preparation process}
During the preparation of this work the authors used Claude (Anthropic, models
\texttt{claude-opus-5-5} and \texttt{claude-fable-5-2}) to draft the manuscript and the
supplementary material from the source code and documentation of Syxplain, the result
records of the runs and an earlier draft written by the authors. All numbers in Section~\ref{sec:examples} were taken from the run
records, and the references were checked against Crossref. After using this tool, the
authors reviewed and edited the content as needed and take full responsibility for the
content of the published article.

\section*{Acknowledgements}
We gratefully acknowledge the support of the HUN-REN AI Service Center, which provides
critical resources and infrastructure in the form of inspiration, education, consultation,
and technology to the research community. Its mission to address researchers' needs in AI
and to enable world-class results in scientific inquiry has been instrumental in advancing
our work.

We are grateful for the possibility to use the SLURM Platform Service of the HUN-REN Cloud
(see H\'{e}der et al.~\cite{heder2022elkh}; \url{https://science-cloud.hu/}) which helped us
achieve the results published in this paper.

\bibliographystyle{elsarticle-num}
\bibliography{references,related-work/related}

\clearpage


\section*{Supplementary material}

# Supplementary material

## Syxplain: A language-model agent system for interpretable equation discovery with symbolic regression

Use cases of the coherence check

This document shows, on three use cases, how Syxplain chooses its recommendation when the context of the data and the literature take part in the selection. The first runs on a synthetic system whose generating equations are known, with invented literature (pseudopapers), and is analysed for two targets (runs 1a and 1b); the second runs on the measured soil data of the main text; the third is a time series of observed river water temperature, and shows how the symbols of a time series are found (Section S5.1). Section 3 of the main text summarises the three use cases; this document gives the complete expressions, the candidates beside each recommendation, the supplied literature and the result records, and further details of the software (Section S8). An expression is the right-hand side of an equation for the target; the main text speaks of equations and models. The use cases are a demonstration of the behaviour of the software, not a benchmark: each is a single run, and runs are not deterministic.

## S1 The abstraction used by the coherence check

This section repeats the abstraction of Section 1.1 of the main text, on which the rules of Section S2 build. A dataset is described in three spaces. The symbol space holds the variables of the data (the features and the target), each with its meaning and unit as the user describes it. The operator space holds the operators and the simple functional blocks from which expressions are built (for example $+$, $\times$, $/$, log, exp, a saturation block $x/(K + x)$). The formula space is the complete set of relationships among subsets of the symbols. For the symbols $a$, $v$, $s$, $t$ the relationships $v = a\,t$ and $v = s/t$ are two such relationships: each connects a subset of the symbols, and the expression for the target is only one relationship among several.

The search for an expression moves in the operator space over the symbol space. The coherence check places the result in the formula space: the literature states relationships among the symbols (for the target and among the other variables), and the context gives each symbol a physical meaning. The context is used in a simplified way: if a variable has a physical meaning with a plausible range, the values of the expression are compared with that range for characteristic values of the data.

## S2 Selection of the recommendation

The selection is coherence-based first and metric-based second, as in Section 2.2 of the main text.

There are two kinds of literature research: the web literature research (the default) and the reading of literature supplied by the user as text. Either can be turned off, but a run must request at least one of them. The web literature research needs an OpenAI key; without one it

is skipped with a warning. Both return equations for the target, relationships among the other variables, and four kinds of statement about the target: that a variable is not a cause, that the target rises or falls with a variable, a limiting value, and the ranges in which such systems are operated. Each comes with the conditions under which its source states it. At most 12 equations are kept per run, those of the supplied literature first.

The context gives the realistic limits of the target, which an LLM derives from its meaning and unit (for example, a concentration cannot be negative). An expression conflicts with the context when, for values of its variables inside the range of the data, it returns a value beyond one of these limits by more than 5 % of the measured span of the target. It also conflicts when it returns no number there, or a value more than two spans outside the measured range of the target; these two rules apply whether or not the context gave limits. The test uses 1500 values of each variable across its measured range and the points halfway between neighbouring measured values, with the other variables taken from 25 measured rows.

An expression is called coherent when it conflicts neither with the context nor with a statement that is valid for the conditions of the data. Supplied literature is treated as valid; each statement of the web literature research is labelled by the LLM as valid, of unknown validity or not valid. Expressions that are not coherent are removed from the selection. The candidates are the expressions that pass the guards of the selection: a successful fit, a CV $R^2$ above zero, a fit that is not rated poor and parameters that the data determine (condition number of $J^\top J$ at most $10^{12}$, with $J$ the Jacobian of the fit). The last two guards are dropped when no expression passes them. Equations of the literature are counted among the candidates only when no discovered expression is coherent; in that case a coherent equation of the literature is recommended.

Among the coherent candidates the metric is applied, which is the cross-validated root mean squared error (RMSE) on the training rows, with five folds (three when fewer than 25 rows are fitted). All candidates within one standard error of the lowest RMSE are equally good; among them the agent's choice is taken, and otherwise the simplest. Statements of unknown validity never remove an expression; they are applied only between equally good expressions. The held-out rows and the folds are drawn with a fixed seed (0), so repeated runs on the same data use the same rows.

The expression with the best metric overall is shown beside the recommendation when it conflicts, with the distance between the two: the difference of their cross-validated RMSE, divided by the standard error across folds of the RMSE of the expression shown. When no discovered expression is coherent and an equation of the literature is recommended, the expression shown is the one that would have been recommended without the context and the literature: the agent's choice, and otherwise the simplest, among the discovered expressions within one standard error of the lowest RMSE. When the expression shown uses a variable that, according to a statement, is not a cause, the statement is tested on the data. On the training rows, the share of the variance of the recommendation's residuals that the variable explains is estimated, as the larger of the share explained by the means of the residuals in up to ten bins of the variable (adjusted for the number of bins) and the squared rank correlation. A variable counts only when its relation with the residuals is significant at the 0.05 level after a Holm correction over all variables and its share is at least 5 %; otherwise the share is reported as 0. Categorical variables are not tested. If the share is at least half, the data contradict the statement, and the software reports that the case “may be a paradigm shift”; below half it reports a more likely *wrong relationship*. This classification is an indication for the user and does not change the recommendation.

Relationships of the literature among the other variables are measured on the held-out rows, as published and with their constants fitted again on the training rows. A relationship holds when its $R^2$ on the held-out rows is at least 0.9 as published, holds in form when it reaches 0.9 only with the constants fitted again, holds partly from 0.5, and otherwise does not hold. A

relationship that holds indicates that the literature applies to the conditions of the data; one that does not indicates that the conditions differ.

The recommendation is then tested by the coherence checks, each of which returns agrees, caution or conflict (pass, warn and fail in the result records); the worst result is the overall verdict. The fit agrees with the noise ceiling when the CV $R^2$ reaches 90 % of it and is a caution from 70 %; the holdout agrees when the CV $R^2$ exceeds the holdout $R^2$ by at most 0.05 and is a caution up to 0.15. Each expression also has a rating of its fit, which is given before the held-out rows are scored: good when its CV $R^2$ is at most 0.02 below the noise ceiling (or twice the standard deviation of the ceiling, if that is larger) and no strong shortcoming was diagnosed, adequate when it is at most 0.10 below, and poor otherwise. Expressions are identified by a letter and a number: S for an expression found by symbolic regression, M for a formula of the agent, L for an equation of the literature.

## S3 Use case 1: a synthetic system and its pseudopapers

The synthetic system is a fictitious thin-film coating line with 200 samples (`coating_line.csv`, generated by `generate.py` with seed 20261119). It does not describe a real device. Its generating equations are

$$\text{chamber_pressure} = 15 + \text{precursor} + 4\,\text{flow}, \tag{S1}$$

$$\text{rate} = \frac{0.06\ \text{temp} \cdot \text{precursor}}{2.5 + \text{precursor}} - 0.4\,\text{flow}, \tag{S2}$$

$$\text{thickness} = \text{rate} \cdot \text{dep_time}, \tag{S3}$$

$$\text{grain_size} = -2 + 0.9\sqrt{\text{thickness}} + 0.05\,\text{anneal_temp} - 0.015\,\text{power}, \tag{S4}$$

$$\text{sheet_resistance} = \frac{200}{\text{thickness}} + \frac{8000}{\text{grain_size} \cdot \text{thickness}}, \tag{S5}$$

$$\text{transmittance} = 92\ \exp(-0.004\,\text{thickness}). \tag{S6}$$

Humidity affects no other variable. Every measured column carries its own noise (Table S1).

Table S1: Variables of the synthetic coating line. Settings are drawn uniformly from the given range; measured columns add the given noise to the generating equation.

| Variable | Unit | Generation |
|---|---|---|
| `precursor` | Pa | setting, 1 to 12 |
| `temp` | deg C | setting, 150 to 250 |
| `flow` | L/min | setting, 0.5 to 4 |
| `power` | W | setting, 50 to 300 |
| `dep_time` | min | setting, 5 to 60 |
| `anneal_temp` | deg C | setting, 200 to 500 |
| `humidity` | % | 20 to 60, no effect |
| `chamber_pressure` | Pa | generating equation plus normal noise, standard deviation 1.5 |
| `rate` | nm/min | generating equation plus normal noise, standard deviation 0.5 |
| `thickness` | nm | generating equation with 3 % relative noise, plus normal noise with standard deviation 1.0 |
| `grain_size` | nm | generating equation plus normal noise, standard deviation 1.5 |
| `sheet_resistance` | ohm/sq | generating equation with 4 % relative noise |
| `transmittance` | % | generating equation plus normal noise, standard deviation 1.0 |

The pseudopapers serve as the published literature on this type of coating line. They are invented, which their first lines state. They were given to Syxplain as supplied literature. The text is:

```
# Pseudo-papers for the synthetic coating line

FICTITIOUS. These notes are invented for a demonstration of Syxplain. They describe
    no
real study, and the "coating line" does not exist. They play the role of the
    published literature on this
type of coating line.

## Note 1. Operating window of the reactor type
The reactor type is operated at precursor partial pressures of 0.1 to 20 Pa,
    substrate
temperatures of 100 to 300 deg C and carrier flows of 0 to 6 L/min. The chamber is
    sealed
during deposition, so the humidity of the laboratory air does not reach the film.
    Films
are produced from 5 to 1000 nm, with grain sizes of 5 to 100 nm.

## Note 2. Chamber pressure
The gauge reads the base pressure plus the partial pressures of precursor and carrier
     gas:
    chamber_pressure = 15 + precursor + 4 * flow        (Pa)
It is therefore determined by the two settings and is not an independent cause.

## Note 3. Precursor supply
Growth is limited by adsorption of the precursor: the rate rises with the precursor
partial pressure and saturates (Langmuir form, precursor / (K + precursor)); it does
    not
fall again at high pressure. Carrier gas dilutes the precursor at the surface, so the
rate decreases with flow.

## Note 4. Steady-state growth
After a short start-up the rate is constant during a run, so
    thickness = rate * dep_time                          (nm)
and the rate does not depend on how long the deposition lasts.

## Note 5. Grain growth
Grains coarsen with film thickness and with the annealing temperature, and are
    refined
by plasma power:
    grain_size = g0 + a * sqrt(thickness) + b * anneal_temp - c * power      (nm)
Annealing changes the film through its grain structure.

## Note 6. Electrical transport
The sheet resistance is the resistivity divided by the thickness,
    sheet_resistance = 10 * rho / thickness              (ohm/sq; rho in micro-ohm cm
    )
Grain boundaries scatter electrons, so rho rises as grains get smaller and tends to a
finite bulk value for large grains.

## Note 7. Optics
The transmittance at 550 nm decays exponentially with thickness (Beer-Lambert law).
```

These notes agree with the generating equations. For run 1a one false sentence was added at the end of Note 3:

```
In the operating window the growth is
limited by mass transport, so the rate does not depend on the substrate temperature.
```

In the generating equation (S2) the rate does depend on the temperature, so with this sentence the supplied literature contradicts it.

## S3.1 Run 1a: the data contradict the literature

The target is `rate`, and the features are `precursor`, `temp`, `flow`, `power`, `dep_time`, `humidity` and `chamber_pressure`. Both kinds of literature research were used; the supplied literature was the pseudopapers with the false sentence. Of the 200 rows, 160 were used for training and 40 were held out. Eight statements were read from the pseudopapers, among them “`temp` is not a cause” (Note 3, stated “in the operating window”), “`humidity` is not a cause” (Note 1), “`chamber_pressure` is not a cause” (Note 2), “`dep_time` is not a cause” (Note 4), “increasing in `precursor`” and “decreasing in `flow`” (Note 3). The web literature research returned three statements, all with unknown validity, and five equations, three of which could be fitted on the data, two of them with the temperature.

The recommendation is an equation of the literature with two parameters, the saturation form of Note 3, which the web literature research also found:

```
11.32 * 0.3281 * precursor / (1 + 0.3281 * precursor)
```

It is recommended because no discovered expression is coherent: 2 of 39 candidates are coherent, and both are equations of the literature (the 39 include four equations of the literature). The discovered expression shown beside it is the agent’s choice, S16, which would have been recommended without the literature:

```
((temp * log(log(precursor / 0.2428))) - exp(flow)) * 0.03476
```

Its CV RMSE (0.521) is within one standard error of the lowest of all expressions (S23: 0.503, standard error 0.019). It is better than the recommendation by 38.1 standard errors (S23 by 53.8) and conflicts with the literature in three points: it uses `temp`; it gives no number on 7.7 % of the operating window of Note 1; and it does not stay finite as `precursor` becomes large. The agent’s second choice has the form of the generating equation (S2) and conflicts only with the false sentence:

```
(11.81+0.06028*(temp-200))*precursor/(2.353+precursor)+(-0.4078)*flow
```

Table S2: Run 1a (`b8c52398`). Holdout $R^2$ is measured once on the 40 rows not used to fit or select any expression; CV $R^2$ is out of fold on the 160 training rows. The noise ceiling of the data is $R^2 = 0.912$.

| Expression | Holdout $R^2$ | CV $R^2$ | Rating of the fit |
|---|---:|---:|---|
| Recommendation (equation of the literature, L54) | 0.467 | 0.555 | poor |
| Agent’s choice (S16), conflicts with the literature | 0.899 | 0.947 | good |
| Lowest CV RMSE (S23), conflicts with the literature | 0.914 | 0.950 | good |
| Agent’s second choice (M3), form of the generating equation | 0.927 | 0.948 | good |
| Equation of the web literature research with `temp` (L49) | – | 0.881 | – |

Tested on the data, the statement about the temperature does not hold. The recommendation leaves a part of the rate unexplained, and the temperature, which the literature states is “not a cause”, explains 78 % of that part (the threshold is 50 %). Humidity and deposition time explain 0 %, chamber pressure 9 %. The coherence check therefore reports:

> “The data speaks against the literature here, so this may be a paradigm shift: temp explains 78% of what the recommendation leaves unexplained (the literature states it for: in the operating window).”

The relationship `chamber_pressure = 15 + precursor + 4 * flow` of Note 2 holds in the data as published ($R^2 = 0.95$), so in this point the literature applies to the conditions of the data.

In this run the recommendation is an expression that agrees with the literature, as the rule of Section S2 requires, and its fit is rated “poor”. The overall verdict is conflict, because the CV $R^2$ of the recommendation (0.555) is 61 % of the noise ceiling (0.912). The user is shown the recommendation, the agent’s discovered choice, the distance between them and the result of the test of the statement. The equation of the web literature research that contains the temperature and fits the data (L49) was removed from the selection by the same false sentence, because supplied literature is treated as valid.

## S3.2 Run 1b: a wrong relationship

The target is `sheet_resistance`, and the features are all other columns except `transmittance`. Both kinds of literature research were used; the supplied literature was the pseudopapers without the false sentence, so the supplied literature agrees with the generating equations. 160 rows were used for training and 40 were held out. Seven statements were read from the pseudopapers, among them “`anneal_temp` is not a cause” (from the sentence “Annealing changes the film through its grain structure” of Note 5), “decreasing in `thickness`” and “decreasing in `grain_size`” (Note 6). In the generating equation (S5) the annealing temperature acts only through the grain size.

The recommendation is the agent’s own expression, with two parameters and complexity 7:

```
(262.4 + 5993/grain_size)/thickness
```

It has the form of the generating equation (S5), $(200 + 8000/\text{grain_size})/\text{thickness}$, with other constants. 10 of 36 candidates are coherent. The expression with the best metric is

```
((7559 / grain_size) + 228.1) / ((thickness + 1.953) - inv((17.26 - grain_size) - (
    thickness / (anneal_temp / 1.3))))
```

It is better than the recommendation by 1.9 standard errors and conflicts with the literature in three points: it uses `anneal_temp`; it is not decreasing in `thickness` (it reverses in 3 % of the tested settings); and it is not decreasing in `grain_size` (it reverses in 15 % of the tested settings). Another choice of the agent was removed for the same kind of conflict (not decreasing in `grain_size` in 8 % of the tested settings).

Table S3: Run 1b (`e57c0bfa`). Scores as in Table S2.

| Expression | Complexity | Holdout $R^2$ | CV $R^2$ | Rating of the fit |
| --- | ---: | ---: | ---: | --- |
| Recommendation (M5), coherent | 7 | 0.988 | 0.988 | adequate |
| Best metric (S33), conflicts with the literature | 20 | 0.992 | 0.993 | good |
| Equation of the literature, `rho/thickness` (L42) | 5 | 0.954 | 0.963 | adequate |

Tested on the data, the annealing temperature explains 13 % of what the recommendation leaves unexplained, below the threshold of 50 %. The coherence check reports:

> “The data does not speak against the statements it breaks, so this is more likely a wrong relationship.”

Three of the five relationships of the literature hold (Table S4). From the relationship `thickness = rate * dep_time`, which holds, Syxplain also composed an equation for the target and fitted it (CV $R^2 = 0.862$):

```
sheet_resistance = rho_film / ((rate * dep_time) * 1e-9)
```

The coherence check adds a note that the recommendation uses `grain_size` together with `thickness`, which the literature connects, so the user should check that the same effect is not counted twice.

Table S4: Run 1b: relationships of the literature among the other variables, measured on the held-out rows as published and with the constants fitted again.

| Relationship | $R^2$ as published | $R^2$ fitted again | Result |
| --- | ---: | ---: | --- |
| `chamber_pressure = 15 + precursor + 4 * flow` | 0.948 | 0.946 | holds |
| `thickness = rate * dep_time` | 0.981 | 0.981 | holds |
| `grain_size = p1 + p2 * sqrt(thickness) + p3 * anneal_temp - p4 * power` | – | 0.949 | holds in form |
| `rate = p1 * precursor / (p2 + precursor)` | – | 0.467 | does not hold |
| `rate = A_rate * exp(-E_app / (R_gas * (temp + 273.15)))` | – | 0.416 | does not hold |

The last two relationships use one variable each and are stated by their sources for the other variables held fixed, while in the data the other settings vary too.

The expression with the best metric is longer, uses a variable that acts only through another one, and reverses its response in a part of the settings. The coherent recommendation is simpler, has a holdout $R^2$ lower by 0.005 (0.9878 against 0.9924) and has the form of the generating equation.

# S4 Use case 2: the context on measured soil data

The data are the soil phosphorus data of the main text: 119 samples, target `al_p2o5`, features `mehlich3_p`, `organic_matter`, `usda_soil_type`, `lime_content` and `ph_kcl`. Only the web literature research was used. 95 rows were used for training and 24 were held out, the same rows in both runs described here. The noise ceiling is $R^2 = 0.489$.

The first run (run `ce1736aa`) did not use the context in the selection. Its recommendation was

```
exp(ph_kcl * 0.6632) + ((((mehlich3_p + (55.98 - (organic_matter * 32.32))) / (
    lime_content - 0.888)) - mehlich3_p) + exp(7.24 - (95.66 / mehlich3_p)))
```

with CV $R^2 = 0.670$ and a fit rated “good”, but with holdout $R^2 = -0.067$. The expression divides by $\text{lime_content} - 0.888$, so at a lime content of 0.888 it divides by zero. This value lies between measured samples (0.84 and 1.01 to 1.21), and the four samples just above it are four of the eight highest measured targets. The expression fitted these samples closely and reached a negative $R^2$ on the held-out rows.

In the second run (run `8a63a235`), which used the context, the software derived from the meaning of the target a realistic lower limit of 0, with the reason: “AL-P2O5 is a concentration and cannot

be negative, but no upper limit follows from its stated meaning without a specified unit.” Seven of the stored expressions conflict with the context. Five of them return values below this limit (for example $-134.2$ at the smallest measured pH); none of these is a candidate. The other two are among the seven candidates and were removed by the rule of the measured range (Section S2), which is tested first. The check reports, for example:

> “gives $-1.58$e+04 for mehlich3_p near 540, inside the range of the data (3.28 to 540), while the measured al_p2o5 lies between 15 and 1800 (the context)”

Both divide by the lime content minus 0.89, as the recommendation of the first run did. The recommendation is an expression found by symbolic regression, the agent’s choice, with four parameters and complexity 18:

```
exp(((mehlich3_p * -0.01687) + square(log(mehlich3_p * 0.1032) * 0.7701)) + (srt(
    ph_kcl) - -1.899))
```

Because of the exponential it cannot be negative. 5 of 7 candidates are coherent with the context.

Table S5: Use case 2. Holdout $R^2$ on the 24 rows not used to fit or select any expression; CV $R^2$ out of fold on the 95 training rows. Both runs used the same rows.

| Expression | Holdout $R^2$ | CV $R^2$ | Rating of the fit |
|---|---|---|---|
| First run, recommendation (divides by lime_content − 0.888) | $-0.067$ | 0.670 | good |
| Second run, recommendation (S44), coherent | 0.525 | 0.497 | good |
| Second run, best metric (S27), conflicts with the context | 0.626 | 0.549 | adequate |
| Second run, best equation of the web literature research (L50) | 0.426 | 0.103 | poor |

In the second run the expression with the best metric was only 0.4 standard errors better than the agent’s choice, so the two were equally good and the agent’s choice would have been recommended without the context as well. The run shows that the check operates: the limit was derived, and two candidates were removed for values far outside the measured range. It did not change the recommendation. The removed expression S27 also had the higher $R^2$ on the held-out rows of this run (0.626); it is removed because between the measured lime contents it returns values such as $-15\,800$.

The overall verdict is caution, from the comparison with the effects of a random forest (SHAP): the recommendation uses `mehlich3_p` (62 % of the forest’s attribution) and `ph_kcl` (10 %) and agrees with the forest on both, but does not use `lime_content` (19 %) and `organic_matter` (8 %). Table S6 shows where the residual depends on the lime content: mainly in the four samples named above. Outside these four rows the rank correlation between the lime content and the residual of the recommendation is 0.14. Whether the four samples show a real effect or a measurement problem cannot be decided from these data.

The web literature research returned three equations, which were fitted (CV $R^2$ of 0.10 or below), and one statement: the range of pH for which the source measured its relationship (4.05 to 6.09), stated for “agricultural pseudogley soils from eastern Croatia”. Its validity for the conditions of the data is unknown, so it removed no expression; the recommendation agrees with it.

Table S6: Use case 2: residual of the recommendation by lime content, computed after the run on all 119 rows (measured minus predicted).

| Lime content (%) | Rows | Mean measured `al_p2o5` | Mean residual |
| --- | ---: | ---: | ---: |
| 0 | 61 | 277 | +2 |
| above 0, up to 0.89 | 18 | 177 | −7 |
| above 0.89, up to 1.25 | 4 | 1376 | +714 |
| above 1.25 | 36 | 335 | +66 |

# S5 Use case 3: a time series

## S5.1 Earlier values of a time series as symbols

For a table without time, the symbol space consists of the columns; for a time series it must also contain earlier values, which have to be chosen. The target of today can depend on its own values of earlier days, and on how far the series was, on earlier days, from the value predicted from its past. Which of these earlier values exist as symbols is decided before the search in the formula space starts.

Syxplain takes this decision from the data: before the first symbolic regression search, it runs an automatic seasonal ARIMA search with the current features as regressors (`auto_arima` of the `pmdarima` library, here called auto-SARIMAX) on the training rows (of the longest series, when the data hold several), and the orders of that search determine the new symbols:

- the orders $p$ and $d$ give the target 1 to $p + d$ steps back; the seasonal orders $P$ and $D$ add, for each of the $P + D$ earlier seasons, the target one season back and the $p + d$ steps before it (for monthly data with $p + d = 1$ and one season: 1, 12 and 13 steps back);

- the order $q$ (and the seasonal $Q$) gives the errors of that fit at earlier steps. An error is the measured value minus the value the fit predicted one step ahead from earlier measurements only. It is therefore known before the row on which it is used, on the training rows and on the held-out rows alike.

The search tries $p$ and $q$ up to 5, with at most six features as regressors. A seasonal fit with a season of one calendar year is tried when the year has 2 to 24 steps and the training rows cover at least three years. At most eight symbols are added, the nearest in time first. The ARIMA model itself is never a candidate: it adds symbols, the symbolic regression determines which of them an expression uses, and the selection of the recommendation (Section S2) is unchanged. The order search is deterministic: the same training rows and regressors give the same symbols. The software can alternatively let an LLM propose time-dependent features, or combine both (setting `DISCOVERY_SERIES_FEATURES`); the orders are the default. In the software and in its result records, the symbols are called features. In this section and the next, “error” always means an error of the auto-SARIMAX fit; the differences between measured values and the values of an expression are called residuals.

A time series need not be evenly spaced. The step is the typical distance between two neighbouring measurements (their median, averaged over the distances of one step), and a value “$k$ steps earlier” is read on the line between the two measurements around that moment when they are at most 1.5 steps apart; a longer gap gives a missing value.

The order search was also tested outside the software on six public time series: the orders, then the symbols, then one symbolic regression search with the same settings for every series (PySR; operators $+$, $-$, $\times$, $\div$, exp; 80 iterations, 40 populations, expressions up to size 22). The first

80 % of each series in time were used for fitting, the last 20 % for testing. Table S7 compares the result with the value of one step earlier, with the auto-SARIMAX model itself and with the rate equations that Syxplain searches with SINDy, which use the present value of the target only.

Table S7: Local trial: RMSE on the last 20 % of each series, one step ahead (lower is better). “Expression” is the symbolic regression on the symbols given by the orders; in the last column the earlier errors were offered as well. One fit per cell. The SINDy column was computed in the same trial with Syxplain’s SINDy code and is not part of the file `time_series_trial_local.json`.

| Series | Orders $p, d, q$ | As one step earlier | SINDy rate equation | Auto-SARIMAX itself | Expression, earlier values | Expression, with earlier errors |
| --- | --- | ---: | ---: | ---: | ---: | ---: |
| River water temperature, daily | 2, 1, 1 | 1.060 | 1.023 | 0.720 | 0.592 | 0.663 |
| Nile yearly flow | 1, 1, 1 | 153.1 | 151.3 | 125.8 | 128.8 | 132.2 |
| Lynx trapped per year | 2, 0, 2 | 1006.4 | 1006.0 | 816.5 | 680.6 | 680.6 |
| Sunspots per year | 3, 0, 2 | 33.3 | 32.7 | 19.6 | 23.6 | 19.6 |
| Airline passengers, monthly | 1, 1, 0; season 0, 1, 0 | 52.5 | 51.9 | 17.3 | 18.6 | – |
| Wine sales, monthly | 4, 1, 1; season 1, 0, 1 | 7518.3 | 7674.9 | 2476.5 | 2631.3 | 2630.8 |

With the earlier values as symbols, the expression has a lower RMSE than the auto-SARIMAX model in two of the six series (river: 0.592 against 0.720; lynx: 680.6 against 816.5) and a higher RMSE in four, by 2 % (Nile) to 20 % (sunspots). For the lynx series the expression is a ratio of the last two years, which a linear model cannot represent:

```
3637.1238 / ((y_lag2 + 1466.2201) / y_lag1)
```

For the airline passengers the expression is the one that the orders describe (this month is last month plus the change over the same month one year before):

```
y_lag1 + (y_lag12 - y_lag13)
```

The rate equations of SINDy differ from the prediction “as one step earlier” by at most 4 % on these series: they use the present value only, and they smooth the series before they fit. Rate equations are intended for sets of short series of a state that grows or decays, a case that these six series do not test.

A second local comparison used five of the series and Syxplain’s own feature code and holdout, with three symbolic regression fits per cell (Table S8). The two LLM steps were answered by a substitute LLM (`claude-sonnet-5-5`), which received the instructions and inputs of the software unchanged; it is not the model of the hosted instance, so the columns with an LLM are an approximation.

By the median, the symbols from the orders gave a lower RMSE than the features of the LLM on all five series. Adding the LLM’s features to those from the orders left the median RMSE unchanged in three series and raised it in two (lynx: 756.7 against 708.6; sunspots: 23.7 against 19.7). The spread of the three fits is large for the lynx, the sunspots and the Nile, so only for the river and the airline passengers do the ranges of the three fits not overlap. Both trials are small (five and six series, short test spans) and used a plain symbolic regression without Syxplain’s agent and selection, so they show the result on these series only. An earlier error entered the expressions of two series only: the Nile (`flow_l1 - flow_err_l1`, in eight of its twelve fits of the second comparison and in the first trial) and, in the first trial, the wine sales.

Table S8: Local comparison of the sources of the time-dependent symbols: median RMSE of three symbolic regression fits on Syxplain's holdout (the last part in time), one step ahead, with the lowest and highest fit in brackets. “Both”: the LLM is given the orders and the diagnostics of what the fit leaves unexplained, and adds features (key `guided` in the file; its key `both` holds a variant in which the LLM was not given the orders).

| Series | LLM only | Orders only | Both |
| --- | ---: | ---: | ---: |
| River water temperature | 1.006 (0.988–1.076) | 0.657 (0.657–0.657) | 0.657 (0.597–0.658) |
| Lynx trapped per year | 790.1 (766.5–798.7) | 708.6 (680.6–834.4) | 756.7 (663.7–766.5) |
| Sunspots per year | 22.7 (22.7–29.0) | 19.7 (19.0–23.8) | 23.7 (19.3–29.0) |
| Nile yearly flow | 155.7 (155.7–155.7) | 132.2 (132.2–156.4) | 132.2 (132.2–132.2) |
| Airline passengers | 31.5 (28.3–31.5) | 18.6 (18.6–18.6) | 18.6 (18.6–18.6) |

## S5.2 The run on river water temperature

The data are daily means at one river gauge of the US Geological Survey: Neversink River near Claryville, New York (site 01435000), a small forested mountain river without a reservoir upstream. They cover 606 days, from 2023-12-01 to 2025-07-28, without missing days. The target is the water temperature `water_temp`; the features are the air temperature `air_temp` (degrees Celsius) and the discharge `discharge` (cubic feet per second). The water temperature lies between 0.0 and 20.2, the air temperature between $-18.2$ and 25.4. The project description asks for an interpretable expression for the daily water temperature “from the air temperature and the discharge, including the days before”. Only the web literature research was used.

The software treated the rows as one time series along `date` with a step of one day. The auto-SARIMAX search on the training rows, with both features as regressors, gave $p = 1$, $d = 1$, $q = 2$. These orders gave four new symbols:

- `water_temp_l1` and `water_temp_l2`: the water temperature one and two days earlier;
- `water_temp_err_l1` and `water_temp_err_l2`: the error of the auto-SARIMAX fit one and two days earlier.

The first three days have no such history and were left out, so 603 rows remained: the first 482 in time for fitting, the last 121 held out. The first local trial of Section S5.1 gave the orders 2, 1, 1 for this series; it used 480 training rows and the logarithm of the discharge as regressor. The second local comparison, made with the software's own code, gave 1, 1, 2, as here. The residuals of a linear model of the two features have a correlation of 0.675 from one day to the next; with the four symbols added it is 0.291.

125 expressions were fitted; 45 were candidates. The recommendation is expression `S22`, found by symbolic regression, with complexity 21 and four parameters:

```
(exp(air_temp * -0.1138) + ((exp(discharge * -0.007517) + water_temp_l1) + ((air_temp
    - water_temp_err_l1) * 0.3951))) * 0.6827
```

Its holdout $R^2$ is 0.986 on the 121 held-out days (measured once, on rows not used to fit or select any expression); its CV $R^2$ is 0.996 and its CV RMSE 0.405 on the training rows. Its fit is rated “good”, with the remark that its residuals are still correlated from one day to the next (0.34). The expression uses three kinds of symbol: the features of the same day, the water temperature of the day before, and the error of the day before. The last one is the symbol given by $q$: where yesterday's water was warmer than the auto-SARIMAX fit predicted, today's estimate is lowered.

Table S9: Use case 3: the recommendation beside simpler candidates of the same run.

| Expression | What it uses | CV RMSE | Holdout $R^2$ |
| --- | --- | --- | --- |
| `M3` | the two features of the same day, with a lower limit of zero | 1.566 | 0.882 |
| `S10` | the water temperature of the day before, alone | 0.779 | 0.943 |
| `M6` | the features and the day before, with a lower limit of zero | 0.433 | 0.983 |
| `S21` | the features and the day before | 0.418 | 0.984 |
| `S22` (recommendation) | as `S21`, with the error of the day before | 0.405 | 0.986 |
| `S24` (best metric) | with the errors of the two days before | 0.400 | 0.987 |

All 45 candidates were coherent with the context and the literature, so the metric and the agent’s choice determined the recommendation: `S24` has the lowest CV RMSE (0.400, standard error 0.015), four expressions lie within one standard error of it, and among them the agent’s choice `S22` is the simplest. The agent had also recommended `M3` for the case that no earlier water temperature is measured; it was not taken because its CV RMSE is more than one standard error above the lowest.

The context gave no limits, because the description of the target names no unit. The context reading returned: “The target is water temperature, but its unit is unspecified, so no numerical limits can be established without assuming a temperature scale.” The physical lower limit (river water does not fall below $0\,^\circ\mathrm{C}$) was therefore not part of the selection. The agent’s formulas `M3` and `M6` contain a lower limit of zero, which the agent chose from the data.

The web literature research returned eight equations; the best of them, a saturating curve of the air temperature with a term for the discharge (`https://doi.org/10.1029/2010WR009198`), reaches CV $R^2 = 0.934$ without any earlier value. It also returned two statements, “increasing in air temperature” and “decreasing in discharge”, both with unknown validity for the conditions of these data; the source measured the first on weekly means. Statements of unknown validity are applied only between equally good expressions, but here all four equally good expressions disagree with the first statement, so it did not affect the selection; the disagreement is reported as a caution.

The recommendation disagrees with that statement: its response to the air temperature changes sign below about $-10.9\,^\circ\mathrm{C}$, where colder air gives a higher estimate, and ten of the 606 days are below this temperature. A statement labelled valid, or a lower limit from the context, would have removed this expression from the selection.

One further check gives a caution: the expression does not use the water temperature two days earlier, to which the random forest assigns high importance. Its predictions agree with those of the best equation of the literature ($R^2 = 0.959$). The overall verdict is caution.

## S6 Summary of the use cases

In runs 1a and 1b (Table S10) the software kept the coherent recommendation and reported how the data relate to the statement with which the expression shown beside it conflicts: in run 1a the distance is large and the data contradict the statement, in run 1b the distance is small and they do not. In use case 2 the context removed two candidates, and the recommendation was the one that would have been made without it. Use case 3 adds the stage before the selection: for a time series the symbols themselves are found from the data, and one of them, an earlier error, entered the recommendation.

Table S10: The three use cases side by side; use case 1 has two runs.

| | Use case 1 | | Use case 2 | Use case 3 |
|---|---|---|---|---|
| | coating line, run 1a | coating line, run 1b | soil | river |
| *Setup* | | | | |
| Data | synthetic | synthetic | measured | observed time series |
| Target | `rate` | `sheet_resistance` | `al_p2o5` | `water_temp` |
| Literature | pseudopapers with a false sentence, and web | pseudopapers, and web | web only | web only |
| *Selection* | | | | |
| Coherent candidates | 2 of 39[a] | 10 of 36 | 5 of 7 | 45 of 45 |
| What determined the recommendation | a false statement of the literature | true statements of the literature | the context removed two candidates; the agent's choice among equally good ones | the agent's choice among equally good ones |
| Recommendation | equation of the literature | agent's expression | expression of the symbolic regression, the agent's choice | expression of the symbolic regression, the agent's choice |
| *Result* | | | | |
| Holdout $R^2$ | 0.467 | 0.988 | 0.525 | 0.986 |
| Expression shown beside it is better by[b] | 38.1 SE[c] | 1.9 SE | 0.4 SE | 0.3 SE |
| Classification of the conflict | the data contradict the literature | wrong relationship | – | – |
| Overall verdict | conflict | caution | caution | caution |

[a] With four equations of the literature. [b] In standard errors (SE); the expression shown is the one with the best metric. [c] The expression shown is the agent's discovered choice.

## S7 Limitations of the demonstration

- Each use case is one run. Runs are not deterministic, so a repeated run can give another expression.

- The synthetic system and its pseudopapers were written by the authors, who know the generating equations, so this use case does not measure the accuracy of the software.

- Use case 3 is scored one step ahead: every held-out day uses the measured water temperature of the day before. The accuracy of the expression when its own predictions replace the measured earlier values over a longer gap was not tested in the run.

- The symbols of a time series are earlier values and earlier errors of the target only. An effect of a feature that arrives with a delay (for example the air temperature of three days before) is not offered by the orders; the software can add such features with the optional LLM features, which are not the default.

- No use case shows a differential equation. The software searches rate equations for short series of a state, but the statements of the context and the literature are tested on ordinary expressions only, not yet on expressions for the rate of change.

- In all runs so far the web literature research marked its statements as “validity unknown”; no statement of the web literature research has yet removed an expression.

- In run 1b the estimated noise ceiling ($R^2 = 0.730$) is below the CV $R^2$ of the recommendation (0.988). The noise ceiling is an estimate from the data and was too low here.

- The rating of a fit is given before the held-out rows are scored, so a rating “good” can stand beside a poor holdout score, as in the first soil run.

# S8 Further details of the software

This section holds details that the main text leaves out for reasons of length.

Before profiling, the run submits a baseline PySR search on all continuous features, with operators that an LLM chooses from the feature plots, so that the queue time of the cluster overlaps with the agent’s work. Profiling computes correlations, mutual information and permutation importance, and estimates the noise ceiling: the out-of-fold $R^2$ of the better of a random forest and an extra-trees model (100 trees each, at least three samples per leaf), which approximates the best accuracy any model can reach on the data. SHapley Additive exPlanations (SHAP) values of a random forest give the feature importance, the interacting feature pairs and the shapes of the partial effects; the agent receives them as text and as plots. Finished PySR searches return their equations to the discovery session, where they are fitted again and scored like every other model. The catalogue of named laws also holds the logistic and Cobb–Douglas forms, and for each pair of a discovery and a known equation the software records whether the known equation fits better than, as well as, or worse than the discovery.

Each PySR search is one Slurm job and takes minutes of multi-core Julia time. The backend stores the search input in the database and submits a job script through the slurmrestd REST API, authenticated with a Slurm JSON Web Token; the worker runs a pinned PySR version in a Singularity image or a conda environment. The local Slurm emulator runs the PySR searches on the host itself. The worker on the compute node communicates with the backend through four internal endpoints (input, progress, completion and error), each authenticated with a worker token that is compared in constant time. The input is deleted after its first fetch, and a repeated request is refused. The backend also polls the job state every 10 s to detect jobs that end without reporting, resubmits submissions that the cluster rejects for quota limits every 60 s, and stops each PySR search after at most 30 minutes. The worker image contains only NumPy, pandas, SciPy, PySR and an HTTP client; all LLM steps run in the backend. After exploration the orchestrator waits up to 15 minutes for the context reading and the literature research before it fits the equations of the literature.

PySR receives at most 10 000 rows and the fits use at most 5 000. Integer-coded categorical columns with 3 to 10 levels enter the models only as level indicators, and non-numeric columns are excluded. Rate equations found by SINDy are integrated from the start of each trajectory for the five most accurate and the five sparsest equations of a search, over at most 20 trajectories.

The agent loop adds a status line after every reasoning step (remaining budget, running searches, best models), refuses the agent’s first attempt to finish while search results are unread, retries transient LLM errors up to three times, condenses all but the last six steps so that the prompt does not grow with the run, and builds a report from the session if the final LLM step fails. The default budget of six PySR searches includes the baseline search; if the agent fails entirely, the run completes with the baseline search. After the agent stops, search results that it has not read are shown to it in a review pass of up to five steps. In the review pass the agent can read the late results and write to the notebook, but cannot fit or search. All LLM steps are typed

DSPy signatures. With a user's own OpenAI key, the web literature research uses the model `gpt-6.1-sol`.

API keys are random tokens that are shown once and stored only as SHA-256 hashes, with one active key per user. The programmatic API and the MCP endpoint are rate-limited per credential, new analyses to five per minute. The tools of the MCP endpoint are `start_analysis`, `get_analysis_status`, `get_analysis_results`, `list_analyses` and `cancel_analysis`. The table is passed to `start_analysis` as CSV text, by default up to 256 kB; larger files go through the web interface or the REST API. A chat platform connects as one technical account, a Keycloak client with a service account. Continuous integration runs the test suite and checks linting and formatting, and for the frontend also the types and the build. Users' own LLM keys are held in memory for the run and removed from logs and error messages.

In the web interface, the live view also shows the agent's lab notebook. A collapsible report of the results page shows how the equations were found, with the leaderboard, the rejected forms and the searches, the noise ceiling and a diagnosis for each model of the leaderboard. The problem definition can also be imported from a JSON file, and the configuration of a run can be downloaded in the same format. A run can be exported as a PDF report, and its results published through a revocable public link. The REST API is described by an OpenAPI page, and the repository script `examples/api_client.py` submits an example folder, waits for the run to finish, and saves the results and plots. Each equation of the results page offers a data export as CSV or Excel. For time series, the page adds the time features with their origin and, when a rate equation was found, its simulated trajectories against the measured ones; a second tab replays the analysis process. The history lists the user's runs with text search, status filters and live progress, and the profile shows the user's role, the shared results and the API key. Administrators have a control panel with usage statistics, all runs, error trends, cluster status and an audit log; roles are assigned in Keycloak.

# S9 Runs and files

All runs were made on the hosted instance (`https://syxplain.ai1science.net`) with the LLM `gpt-6.1-sol` and were started through its MCP endpoint. The code sets no sampling temperature, so the defaults of DSPy and of the provider apply. The result records, as returned by the REST API, are archived on Zenodo (`https://doi.org/10.5281/zenodo.24755394`); each holds the 25 best models of its run with their scores, the selection, the coherence checks and the notebook. The PySR settings that the LLM chose for each search (operators, iterations, maximum expression size) are in the complete result records.

Table S11: Runs of this document. The version is the commit of the software that was deployed when the run was made.

| Use case | Run id | Date | Version | Minutes | Cost (USD) |
|---|---|---|---|---:|---:|
| 1a, data contradict the literature | `b8c52398-fd4a-4944-bbf8-8c9cbaa1c13c` | 2026-11-22 | `13ebc4d` | 28.3 | 1.14 |
| 1b, wrong relationship | `e57c0bfa-a51a-4b0d-895b-31c7e5b3d2ba` | 2026-11-22 | `13ebc4d` | 21.0 | 1.41 |
| 2, first run | `ce1736aa-0b74-4125-9061-4151a70f806e` | 2026-11-22 | `13ebc4d` | 24.0 | 1.95 |
| 2, second run | `8a63a235-8ac1-4a2e-a2ea-0bf2d05e1518` | 2026-11-22 | `dc76f80` | 11.6 | 1.65 |
| 3, time series | `55fb0c90-b292-4328-b44c-0184e5462e68` | 2026-11-23 | `aa2316a` | 12.6 | 1.32 |

The datasets with their problem descriptions are also in `data/` of the repository: `example_1` (use case 2), `example_2` and `example_3` (use case 1: sheet resistance and growth rate) and

Table S12: Files of the dataset archived on Zenodo (https://doi.org/10.5281/zenodo.24755394).

| File | Content |
| --- | --- |
| *Use case 1: the synthetic coating line* | |
| `coating_line.csv` | the synthetic data, 200 rows |
| `generate.py` | the generator, with the equations and the noise |
| `ground_truth.json` | fits of the generating equations on the measured columns |
| `pseudo_papers_false_sentence.md` | the pseudopapers with the false sentence (run 1a) |
| `pseudo_papers.md` | the pseudopapers (run 1b) |
| `problem_rate.json` | project description, target and features of run 1a |
| `problem_sheet_resistance.json` | project description, target and features of run 1b |
| *Use case 2: the soil data* | |
| `soil_phosphorus.csv` | the data, 119 samples |
| `problem_soil_phosphorus.json` | the problem description |
| *Use case 3: the river water temperature* | |
| `river_water_temperature.csv` | the data (US Geological Survey, site 01435000; public domain, some values provisional) |
| `problem_river_water_temperature.json` | the problem description |
| *Local time-series trials* | |
| `time_series_trial_local.json` | numbers of Table S7 |
| `time_series_feature_sources_local.json` | numbers of Table S8, every fit with its expression |
| *Result records of the five runs (Table S11)* | |
| run_<id>_summary.json | the compact result of each run |
| run_<id>_full.json | the complete result record of each run |

`example_4` (use case 3). The release v1.0.0 of the repository is archived on Zenodo (https://doi.org/10.5281/zenodo.24528561).



\end{document}